\documentclass[11pt,a4paper]{article}
\usepackage[top=24mm,bottom=24mm,left=23mm,right=23mm,headheight=22pt,headsep=6mm,footskip=11mm]{geometry}
\usepackage[T1]{fontenc}
\usepackage{amsmath,amsthm}
\usepackage{newtxtext,newtxmath}

\usepackage{microtype,graphicx,booktabs,array}
\usepackage{xcolor,titlesec,fancyhdr,enumitem,caption,float}
\usepackage[numbers,sort&compress]{natbib}
\usepackage{xurl}
\usepackage[pdfencoding=auto,psdextra]{hyperref}
\definecolor{ink}{HTML}{142F48}
\definecolor{accent}{HTML}{096866}
\definecolor{muted}{HTML}{496074}
\definecolor{hair}{HTML}{B8C8D1}
\hypersetup{pdftitle={Source-Relative Conditioning for Learning Solution Operators in Heterogeneous Media},pdfauthor={Junheng Gao, Qi Xie, Jiangjun Peng},pdfsubject={Supervised field prediction for first arrivals and steady heat conduction},colorlinks,linkcolor=accent,citecolor=accent,urlcolor=accent,bookmarksnumbered=true}
\newcommand{\doi}[1]{\href{https://doi.org/#1}{doi:\nolinkurl{#1}}}
\newcommand{\absfive}{\textsf{C4ABS5}}
\newcommand{\ms}{\textsf{C4MS}}
\newcommand{\rel}{\textsf{C4REL}}
\newcommand{\FV}{\(\mathrm{F}\!\to\!\mathrm{V}\)}
\newcommand{\VF}{\(\mathrm{V}\!\to\!\mathrm{F}\)}
\newcommand{\unit}[1]{\,\mathrm{#1}}
\newcommand{\R}{\mathbb{R}}
\newcommand{\field}{\mathcal{G}}
\newcommand{\para}[1]{\par\addvspace{5pt}\noindent\textbf{#1.}\enspace}
\newcommand{\pg}{\clearpage}

\newcommand{\ttmae}{E_{\mathrm{T}}}
\newcommand{\ulerr}{E_{\mathrm{u}}}
\newcommand{\imb}{B_h}
\newcommand{\figref}[1]{Fig.~\ref{#1}}
\newcommand{\tabref}[1]{Table~\ref{#1}}
\newcommand{\secref}[1]{Section~\ref{#1}}
\newcommand{\appref}[1]{Appendix~\ref{#1}}
\newcommand{\eqn}[1]{Eq.~\eqref{#1}}
\newcommand{\tabfont}{\small\renewcommand{\arraystretch}{1.13}}
\newtheorem{proposition}{Proposition}

\setlist{nosep,leftmargin=1.6em}
\titleformat{\section}{\sffamily\bfseries\color{ink}\fontsize{15.5}{18}\selectfont}{\thesection}{.7em}{}
\titleformat{\subsection}{\sffamily\bfseries\color{ink}\fontsize{12.2}{14.5}\selectfont}{\thesubsection}{.7em}{}
\titlespacing*{\section}{0pt}{11pt}{5pt}
\titlespacing*{\subsection}{0pt}{9pt}{3.5pt}
\renewcommand{\headrule}{\hbox to\headwidth{\color{hair}\leaders\hrule height .45pt\hfill}}
\begin{document}
\thispagestyle{empty}
\pdfbookmark[0]{Source-relative conditioning}{title}
\begin{center}
{\fontsize{22.7}{25.5}\selectfont\bfseries\color{ink}
Source-Relative Conditioning for Learning\\[2pt]
Solution Operators in Heterogeneous Media\par}
\vspace{8pt}
{\large\bfseries Junheng Gao\textsuperscript{1}\qquad Qi Xie\textsuperscript{1}\qquad Jiangjun Peng\textsuperscript{2}\par}
\vspace{2pt}
{\small\textsuperscript{1}Xi'an Jiaotong University\qquad\textsuperscript{2}Northwestern Polytechnical University\par}
{\small\href{mailto:945147367ss@gmail.com}{\texttt{945147367ss@gmail.com}}\par}
\end{center}
\noindent{\sffamily\bfseries\large\color{accent}Abstract}\par\nobreak
\noindent
A surrogate for a localized source must predict how the entire solution field changes when the source moves. We study how to communicate the source position to a convolutional network that also receives a heterogeneous coefficient field. At each of five resolutions, we map the signed displacement from the source to each feature location into channelwise multipliers. We compare this construction with broadcasting a learned source vector at the same five sites in a quarter-turn equivariant architecture. We train separate models for first-arrival traveltimes and steady heat conduction. When both the OpenFWI velocity family and source region change, relative conditioning reduces mean absolute traveltime error by 35.2\% and 22.8\% in the two transfer directions, averaged over three training seeds. For heat conduction, a single training seed gives mean relative \(L^2\) errors of 6.560\% versus 7.407\% on familiar correlation lengths and 5.258\% versus 5.785\% on longer ones. Restricting heat sources to the central region during training leaves large peripheral errors. Moreover, conditioning at five resolutions increases mean heat imbalance relative to conditioning only at the coarsest resolution. These results distinguish the benefits of spatial source information from the effects of source coverage and discrete conservation.

\smallskip
\noindent{\small\textbf{\sffamily\color{ink}Keywords}\quad Neural operators, source conditioning, equivariance, eikonal equation, heat conduction}
\begin{figure}[H]
\centering
\includegraphics[width=.936\linewidth]{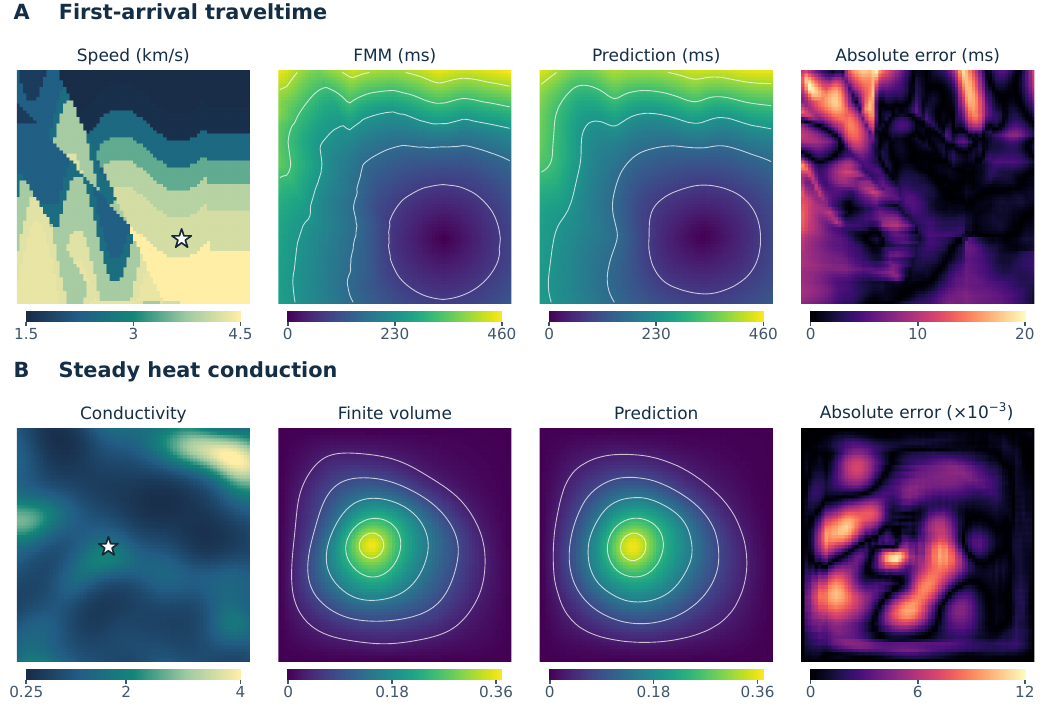}
\caption{\textbf{Two coefficient fields, two roles for a source.} Stars locate the source. Each prediction uses the same color scale and contours as its reference. We show the first stored validation example from the final epoch of each fit. The traveltime error away from the source averages 4.40~ms. The relative temperature error is 3.49\%. The aggregate comparisons use validation-selected checkpoints on separate evaluation media.}
\label{fig:fields}
\end{figure}
\pg
\section{Introduction}
\label{sec:intro}

A source can move without changing the surrounding material. In a seismic velocity model, moving the source changes the first arrival at every receiver. In a conducting body, translating a heater changes both the temperature distribution and the fraction of the input power that leaves through each side. A numerical solver can recompute either field for each configuration. For repeated evaluation across many media and source locations, a natural alternative is to learn the map from the coefficient field and the source coordinate to the entire solution.

The two inputs have different spatial structure. A convolutional encoder sees a coefficient at every grid point, whereas the source coordinate consists of two numbers. A common design embeds these numbers and multiplies the resulting channel vector into the encoded field everywhere. Two receivers with identical local features then see identical modulated features, even if one lies beside the source and the other is far away. Large receptive fields, boundary effects and decoder geometry can resolve this ambiguity. Their effectiveness when a source leaves the training region is an empirical question.

\subsection{Related work}

Operator learning provides a framework for approximating maps between functions \citep{deeponet,kovachki}. In traveltime prediction, the fully convolutional DeepONet of \citet{mei} combines spatial velocity features with a representation of the source location to produce an entire field. The original formulation also uses a reference traveltime to factor the target. Physics-informed Fourier--DeepONet exploits a background solution and the eikonal equation to learn across velocity models \citep{liu}. We use direct supervision of the discrete traveltime field so that a prescribed background field cannot supply the decoder with source distances.

Several approaches already exploit geometry explicitly. Equivariant eikonal neural networks (E-NES) encode geometric relations for continuous source--receiver queries and use physics-based adaptation \citep{enes}. The lower-envelope eikonal neural operator (LENO) builds on distance information and combines arrivals from multiple sources through a lower envelope \citep{leno}. Our question concerns a different choice within a single-source, full-field predictor. With the same number of conditioning sites and trainable parameters, how much does a local displacement help relative to a spatially uniform source embedding?

Heat-source layout prediction supplies a complementary setting. Prior studies construct temperature surrogates from spatial heat layouts, with either numerical labels or physics-informed training \citep{chen,zhao}. Here the network receives the conductivity field and the center of one heater of fixed width. Its input omits the heat-density image. The source coordinate therefore has the same format as in the traveltime problem, while the equation, boundary conditions and physical meaning of the coordinate differ.

A convolutional network can infer position from padding \citep{kayhan}. CoordConv supplies absolute spatial coordinates explicitly \citep{coordconv}, and instance-conditioned segmentation uses offsets from a reference location \citep{condinst}. Our construction maps local source offsets to feature-wise multipliers \citep{film}. The distinction matters on a constant medium, where the exact solution varies in space and changes in padding can suppress implicit position cues.

Group convolutions impose a chosen discrete action by tying weights across orientations \citep{cohen}. Related operator architectures implement such constraints in the Fourier domain \citep{gfno}. Here the symmetry question concerns the product of two features. A geometry-dependent multiplier can destroy an encoder's equivariance unless its orientation channels transform consistently with those of the medium.

\subsection{Scope and contributions}

We construct a spatial multiplier from the signed displacement between the source and the physical center associated with each feature. We characterize which translation constraint it relaxes and when the multiplier preserves quarter-turn equivariance. We then compare the two source representations in the same architecture, retrained for each equation. Separate experiments vary the source sampling region and the number of conditioned layers. For heat conduction we also ask whether a smaller temperature error improves the balance of heat entering and leaving the domain. These tests separate the roles of geometry, sampling and the physical quantity used to assess a prediction.
\pg

\section{Governing equations and the learning problem}
\label{sec:pde}

For a fixed square domain \(\Omega\) and a prescribed set of physical conditions \(\mathcal B\), let \(a\) denote a positive scalar coefficient field and \(s\in\Omega\) a source position. We approximate the map
\begin{equation}
    (a,s)\longmapsto y_h(a,s),\qquad
    \widehat y_h=\field_\theta(a_h,s\,;\Omega,\mathcal B).
    \label{eq:op}
\end{equation}
Here \(h\) is the grid spacing, \(a_h\) is the sampled medium and \(y_h\) is a numerical reference solution. Within each task, \(\Omega\) and \(\mathcal B\) are fixed by the data generator and the readout. Only the medium and source vary at inference. We use square grids with 70 nodes per axis, including both endpoints, and index nodes from zero in row--column order.

\subsection{First-arrival traveltimes}
For an isotropic wavespeed \(v(x)>0\), the first arrival from a point \(s\) satisfies the eikonal equation
\begin{equation}
    \|\nabla T(x)\|_2=\frac{1}{v(x)} \quad (x\ne s),
    \qquad T(s)=0 .
    \label{eq:eik}
\end{equation}
The first arrival is the minimum travel time along admissible paths from \(s\) to \(x\). Even for a uniform speed \(v_0\), the solution on a convex square varies as \(\|x-s\|_2/v_0\). In a heterogeneous medium, the same local speed and distance need not give the same arrival, because a faster path can pass through distant parts of the medium.

We use \(h=0.02\unit{km}\), a side length of \(1.38\unit{km}\), and speeds in \(\mathrm{km\,s^{-1}}\). We compute the reference \(T_h\) by a second-order fast marching method (FMM) \citep{sethian}. Its initial zero contour surrounds the source node. As a consequence, the sampled value there can be nonzero even though the continuum condition in \eqn{eq:eik} is zero. In the main traveltime experiment (T1), we retain the complete numerical label in the loss. For comparability between sources, we exclude the source node when reporting traveltime error.

\subsection{Steady heat conduction}
In a dimensionless unit square centered at the origin, a conductivity \(k(x)>0\) and a localized heat density \(q_s\) determine the steady temperature rise \(u\) through
\begin{equation}
   -\nabla\cdot(k\nabla u)=q_s \quad\text{in }\Omega,\qquad
   u=0\quad\text{on }\partial\Omega .
   \label{eq:heat}
\end{equation}
The source now specifies the center of a finite-width heater. For interior indices \(i\in I\), with \(h=1/69\), we prescribe
\begin{equation}
    w_i(s)=\exp\!\left(-\frac{\|x_i-s\|_2^2}{2\sigma^2}\right),\qquad
    q_i(s)=\frac{w_i(s)}{h^2\sum_{j\in I}w_j(s)},\qquad \sigma=0.035 .
    \label{eq:source}
\end{equation}
This discrete normalization keeps the total supplied power equal to one even for sources close to a wall. We solve a conservative finite-volume discretization with harmonic face conductivities. A fixed mask imposes the homogeneous boundary values on every network output. The mask specifies the temperature on the wall and leaves the outgoing heat flux unconstrained.

\subsection{Common supervision}
For a mini-batch \(\mathcal D\) and the full node set \(\Lambda\), both tasks minimize
\begin{equation}
    \mathcal L(\theta)=\frac{1}{|\mathcal D|\,|\Lambda|}
    \sum_{(a_h,s,y_h)\in\mathcal D}\sum_{i\in\Lambda}
    \bigl(\widehat y_{h,i}-y_{h,i}\bigr)^2 .
    \label{eq:loss}
\end{equation}
We train on traveltime in seconds or on dimensionless temperature. Neither training objective includes a PDE residual, a flux penalty or an auxiliary location loss. All reported field errors measure agreement with the respective discrete solver.
\pg
\section{Source-relative conditioning}
\label{sec:method}

\begingroup
\setlength{\abovedisplayskip}{6pt}
\setlength{\belowdisplayskip}{6pt}
\setlength{\intextsep}{6pt}
Let \(F_\ell(p)\in\R^{c_\ell}\) denote the features at site \(p\) of encoder level \(\ell\). Each level has its own multilayer perceptron \(\phi_\ell\), shared across sites. The absolute gate broadcasts a vector computed from the centered source position \(s\). The relative gate uses the signed displacement from \(s\) to each physical anchor \(g_\ell(p)\).
\begin{equation}
   G_\ell^{\mathrm A}(p,s)=\phi_\ell(s),\qquad
   G_\ell^{\mathrm R}(p,s)=\phi_\ell\big(g_\ell(p)-s\big),\qquad
   \widetilde F_\ell(p)=F_\ell(p)\odot G_\ell(p,s).
   \label{eq:gates}
\end{equation}
In \ms{}, \(G_\ell^{\mathrm R}\) acts before each downsampling step and at the decoder input (\figref{fig:arch}B). A broadcast gate factors out of a \(2\times2\) average. A relative gate can weight the four sites differently.

\begin{figure}[H]
\centering
\includegraphics[width=1\linewidth]{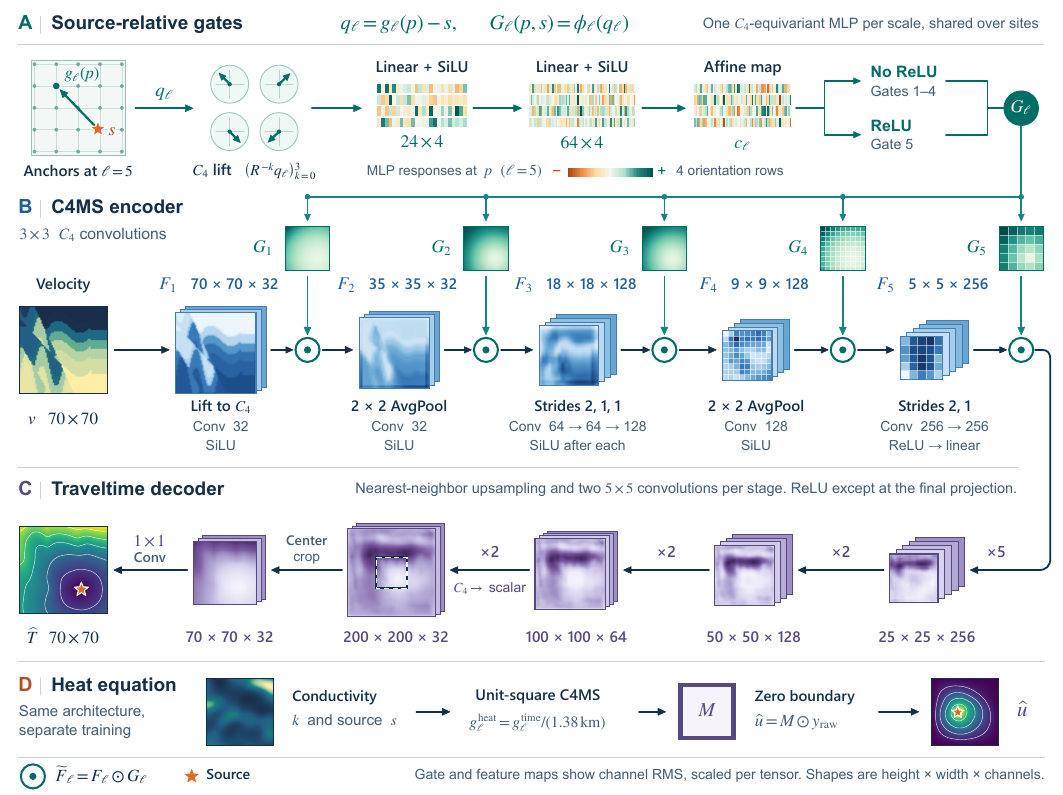}
\caption{\textbf{Multiscale conditioning in \ms{}.} The activations come from the validation examples in \figref{fig:fields}. (A)~Each row corresponds to one orientation of the marked displacement. Orange and teal indicate negative and positive responses, respectively. (B)~Gates multiply features elementwise. Each map shows the root mean square across channels on its own color scale. (C)~Reading right to left, the decoder expands the gated \(5\times5\) tensor and predicts traveltime from the central crop. (D)~The separately trained heat model enforces zero boundary values with a mask.}
\label{fig:arch}
\end{figure}

\subsection{Assigning physical anchors}
For \(n_\ell\) sites per axis spaced \(j_\ell\) input cells apart, the sampling geometry in \appref{app:net} gives
\begin{equation}
   g_\ell(p)=h j_\ell\bigl(p-\tfrac{n_\ell-1}{2}\mathbf 1\bigr).
   \label{eq:anchor}
\end{equation}
In \figref{fig:arch}A, \(s=(0.31,0.29)\unit{km}\) and \(g_5(1,1)=(-0.32,-0.32)\unit{km}\), giving \(q_5=(-0.63,-0.61)\unit{km}\). The outer anchors lie \(0.05\unit{km}\) inside the edges. For heat, we express \(g_\ell\) and \(s\) in the centered unit square.

\subsection{Controlled variants}
All three models use the quarter-turn group \(C_4\). Replacing all five relative gates in \ms{} with broadcast gates gives \absfive{}. This changes the coordinate frame and spatial variation together at fixed parameter count. \rel{} retains only the final relative gate, reducing both parameter count and computational cost.\par
\endgroup
\pg

\section{Geometric properties and representational limits}
\label{sec:theory}

A useful symmetry must act on the correct inputs. Translating a medium while holding its source fixed changes which material surrounds the source. Jointly translating the medium, the source and the physical domain preserves that neighborhood. The distinction can be made precise at the level of a single product.

\begin{proposition}[Fixed and moving sources]
\label{prop:commute}
On a feature lattice, let \(S_t F(p)=F(p-t)\) and \(M_s F(p)=G(p,s)\odot F(p)\). For a fixed source, \(M_s\) commutes with \(S_t\) for every feature field if and only if \(G(p,s)=G(p-t,s)\) at every common site. For an affine anchor satisfying \(g(p)-g(p-t)=d\), the relative product obeys \(M_{s+d}S_t=S_t M_s\).
\end{proposition}
\begin{proof}
Subtract the two orderings at a common site to obtain
\begin{equation}
     (M_sS_t-S_tM_s)F(p)
      =\bigl[G(p,s)-G(p-t,s)\bigr]\odot F(p-t).
     \label{eq:commute}
\end{equation}
Testing one channel at a time gives the necessity, and substitution gives the converse. For the joint shift, \(g(p)-(s+d)=g(p-t)-s\) makes the two coordinate inputs identical.
\end{proof}

Broadcasting satisfies the fixed-source condition for every shift. Consequently, a network built only from shift-equivariant layers and such products would translate its output under a shift of the medium alone. A spatially varying relative gate can relax this constraint. Padding, cropping, strides and finite boundaries can also relax it. Proposition~\ref{prop:commute} is a local statement, and the admissible shifts at different levels can differ.

\begin{proposition}[Compatibility with quarter-turns]
\label{prop:rot}
Let \(R\) be a quarter-turn about the square center. Suppose \(g(Rp)=Rg(p)\), the features transform by \(F'(Rp)=P_R F(p)\), and \(\phi(Rq)=P_R\phi(q)\) for a common channel permutation \(P_R\). Under a joint rotation of medium and source, either product in \eqn{eq:gates} satisfies \(\widetilde F'(Rp)=P_R\widetilde F(p)\).
\end{proposition}
\begin{proof}
The two possible arguments of \(\phi\) transform as \(Rs\) and \(R(g(p)-s)\), respectively. In either case, at the rotated site the product is
\((P_R F(p))\odot(P_R G(p,s))=P_R(F(p)\odot G(p,s))\), since \(P_R\) permutes entries.
\end{proof}

We implement \(P_R\) as cyclic shifts of orientation channels. Here \(Rp\) rotates an index about the center of its own array. The stride-two convolutions start from odd widths (35 and 9), so their centered sampling lattices map to themselves. Pooling covers the even widths (70 and 18) in complete blocks. Nearest-neighbor expansion, a centered crop and the square boundary mask commute with quarter-turns. These conditions concern the four rotations of a square and do not imply equivariance to arbitrary angles or a difference in predictive accuracy.

\subsection{A constant-speed obstruction}
\label{sec:obstruction}
Consider a direct traveltime predictor that receives a constant speed field and only spatially broadcast source features. Suppose every other layer maps a spatially constant input to a spatially constant output. Replicate-padded convolutions, pointwise activations, average pooling on complete windows, nearest-neighbor upsampling and cropping have this property. Induction over the layers gives a constant output \(c(s)\). On any set \(J\) of receivers, its best possible mean squared error for targets \(T_i\) is
\begin{equation}
 \min_c \frac{1}{|J|}\sum_{i\in J}(c-T_i)^2
 =\frac{1}{|J|}\sum_{i\in J}(T_i-\overline T_J)^2,\qquad
 \overline T_J=\frac{1}{|J|}\sum_{i\in J}T_i .
 \label{eq:variance}
\end{equation}
This follows by completing the square. For \(T_i=\|x_i-s\|_2/v_0\), two distinct source distances already make this bound positive. Under absolute loss the corresponding optimal constant is the median of the values \(T_i\), since the one-sided slopes of \(\sum_i|c-T_i|\) straddle zero there. We use this median separately for each source to obtain a lower bound on the MAE of a constant prediction. A relative multiplier can supply spatial variation even on a constant input. Zero padding, a prescribed background solution or a boundary mask can also invalidate the premise. We test the obstruction with a separate padding experiment in \secref{sec:struct}.
\pg
\section{Numerical protocols}
\label{sec:design}

We separate a change in the source region from a change in the coefficient distribution. The central square \(C=\{18,\ldots,51\}^2\) occupies one quarter of the \(68^2\) interior nodes. The outer region \(O\) is the complement of \(C\) in the admissible source set for each task. Splits are made by medium, keeping all sources of a medium together.

\begin{figure}[H]
\centering
\includegraphics[width=.90\linewidth]{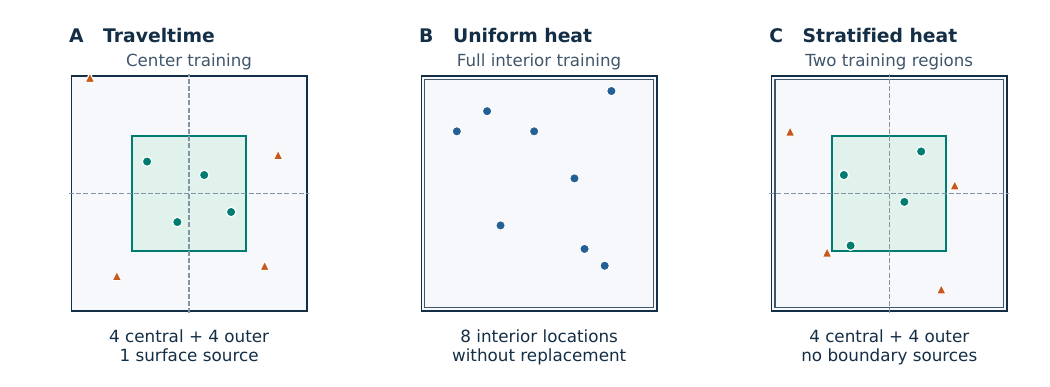}
\caption{\textbf{Source sampling in the three protocols.} The sketches show central (green), outer (orange) and unrestricted interior (blue) draws. Dashed lines separate quadrants. T1 includes one top-row source.}
\label{fig:design}
\end{figure}

\begin{table}[H]
\caption{\textbf{Sample counts and selection rules.} Counts refer to training, validation and evaluation, respectively. T1 counts are per family. H1 and H2 reuse the same conductivity fields.}
\label{tab:design}
\centering\tabfont
\begin{tabular*}{\linewidth}{@{\extracolsep{\fill}}lrrrll@{}}
\toprule
Protocol & Media & Sources per medium & Epochs & Seeds & Selection metric\\
\midrule
T1 & 1,000 / 1,000 / 1,000 & 4 / 4 / 8 & 300 & 7, 19, 23 & Non-source MAE\\
H1 & 400 / 100 / 200 & 4 / 4 / 8 & 100 & 19 & Relative \(L^2\)\\
H2 & 400 / 100 / 200 & 4 / 4 / 8 & 100 & 19 & Relative \(L^2\)\\
\bottomrule
\end{tabular*}
\end{table}

\para{T1. Traveltime under two shifts}
We take velocity maps from the CurveFault-B (F) and CurveVel-B (V) families of OpenFWI \citep{openfwi} and generate new traveltime labels. Training and validation use one central source per quadrant. Evaluation adds four outer sources, one per quadrant. Exactly one lies on the top row, alternating between the upper left and upper right quadrants across media. We train on one family at a time and evaluate on both. The two primary comparisons use the other family and its outer sources. Checkpoint choices were fixed before scoring the held-out media.

\para{H1. Uniform interior heat sources}
We draw distinct source positions uniformly without replacement from the 4,624 interior nodes of each medium. Training and validation conductivities have a correlation-length parameter \(\ell\) uniform on \([0.10,0.20]\). Evaluation uses 100 media from this range (In) and 100 from \([0.28,0.38]\) (Long). Both groups use the same source distribution. Only the coefficient distribution changes in the second group.

\para{H2. Stratified heat sources}
We hold the \ms{} architecture and number of training sources fixed. One fit uses only central locations, the other the full interior, with one source per quadrant in each case. Validation follows the respective training design. We compare both fits on identical evaluation sets of four central and four outer sources per medium, stratified by quadrant. This contrast includes the effect of changing validation coverage.

\para{Optimization}
We use Adam with initial rate \(10^{-4}\), batches of 32 accumulated in groups of eight, and no data augmentation. We halve the rate on a training MSE plateau with patience 20 epochs. We keep the earliest validation minimum. The five-site models share initialization and sample order. See also \appref{app:data}.
\pg
\section{Numerical results}
\label{sec:results}
\subsection{Five relative and five absolute conditioning sites}

For a single source let \(J_s=\Lambda\setminus\{s_h\}\), where \(s_h\) denotes its grid index. We report traveltime mean absolute error (MAE) in milliseconds and relative temperature error in percent,
\begin{equation}
   \ttmae=\frac{10^3}{4{,}899}\sum_{i\in J_s}|\widehat T_i-T_i|,
   \qquad \ulerr=100\,\frac{\|\widehat u-u\|_2}{\|u\|_2}.
   \label{eq:metrics}
\end{equation}
We first average over the four sources of each T1 region or the eight sources of each H1 medium. We then give equal weight to each medium. Relative reductions below use the unrounded means, with \absfive{} as the denominator.

\begin{table}[H]
\caption{\textbf{Matched five-site comparisons.} T1 entries are means and sample standard deviations across three seeds, evaluated on outer sources of the other family at the 300-epoch budget. H1 entries are means for one training seed at the 100-epoch budget. Lower is better in both blocks.}
\label{tab:main}
\centering\tabfont
\begin{tabular*}{\linewidth}{@{\extracolsep{\fill}}lcrrr@{}}
\toprule
Evaluation & Metric & \absfive & \ms & Reduction\\
\midrule
T1 \quad Fault \(\to\) Vel & MAE (ms) & \(29.040\pm3.112\) & \(18.815\pm1.405\) & 35.2\%\\
T1 \quad Vel \(\to\) Fault & MAE (ms) & \(20.994\pm2.747\) & \(16.209\pm0.966\) & 22.8\%\\
\addlinespace[2pt]
H1 \quad In & Relative \(L^2\) (\%) & 7.407 & 6.560 & 11.4\%\\
H1 \quad Long & Relative \(L^2\) (\%) & 5.785 & 5.258 & 9.1\%\\
\bottomrule
\end{tabular*}
\end{table}

\begin{figure}[H]
\centering
\includegraphics[width=.97\linewidth]{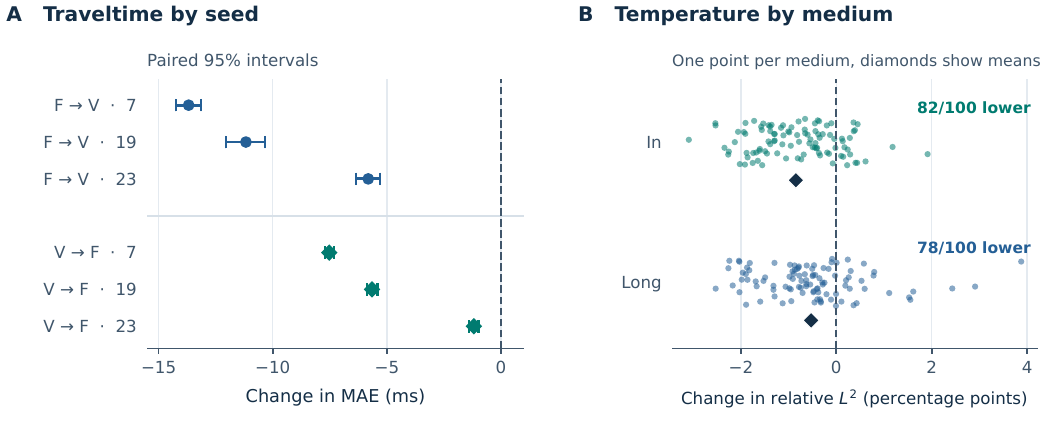}
\caption{\textbf{Differences on the same media, \ms{} minus \absfive{}.} Negative values favor relative conditioning. (A) Each dot is a mean over 1,000 media, with a paired 95\% bootstrap interval for that training seed. (B) Each point is one medium's eight-source mean difference, in percentage points. Vertical jitter separates observations.}
\label{fig:paired}
\end{figure}

\para{Traveltime}
Relative conditioning lowers MAE for all six seed--direction pairs at the full budget (\figref{fig:paired}A). The gain depends on the training run. In the \VF{} direction the gain ranges from 1.18 to 7.52~ms, well beyond the width of an individual interval. A shorter budget gives weaker evidence in some cases (\appref{app:budget}).

\para{Temperature}
Relative conditioning lowers the eight-source mean on 82 of 100 In media and 78 of 100 Long media. The mean paired differences are \(-0.847\) percentage points with interval \([-1.022,-0.673]\) and \(-0.528\) with interval \([-0.734,-0.315]\). Interior MAE also decreases, from \(2.433\) to \(2.007\) and from \(1.743\) to \(1.474\), respectively, in units of \(10^{-3}\).

\para{Uncertainty}
We resample paired media within groups, keeping sources together. Intervals use percentiles 2.5 and 97.5 of 10,000 resampled means for T1 and 20,000 for the post hoc H1 analysis. For heat they measure variation across media for a single fitted pair.
\pg

\subsection{Where does source coverage matter?}
\label{sec:coverage}

\para{Moving the source in a fixed collection of media}
The T1 evaluation includes central and outer sources in each held-out medium. We can therefore inspect a source shift within one velocity family as well as a simultaneous change of source region and family. \tabref{tab:regions} gives all four combinations. The mean difference between the five-site models is \(0.35\)--\(0.62\)~ms in the center and \(4.78\)--\(10.22\)~ms outside. The relative reduction also increases, from roughly 10\% in the center to 23--35\% outside.

\begin{table}[H]
\caption{\textbf{Traveltime error by source region.} Non-source MAE (ms), mean \(\pm\) sample standard deviation across the three T1 seeds. F and V denote CurveFault-B and CurveVel-B. Each row uses the same evaluation media for the central and outer columns.}
\label{tab:regions}
\centering\tabfont
\begin{tabular*}{\linewidth}{@{\extracolsep{\fill}}lrrrr@{}}
\toprule
 & \multicolumn{2}{c}{Central sources} & \multicolumn{2}{c}{Outer sources}\\
\cmidrule(lr){2-3}\cmidrule(l){4-5}
Train \(\to\) evaluate & \absfive & \ms & \absfive & \ms\\
\midrule
\(\mathrm{F}\to\mathrm{F}\) & \(3.706\pm0.096\) & \(3.351\pm0.170\) & \(25.729\pm5.679\) & \(17.701\pm2.484\)\\
\FV & \(5.901\pm0.127\) & \(5.285\pm0.248\) & \(29.040\pm3.112\) & \(18.815\pm1.405\)\\
\VF & \(4.234\pm0.107\) & \(3.794\pm0.079\) & \(20.994\pm2.747\) & \(16.209\pm0.966\)\\
\(\mathrm{V}\to\mathrm{V}\) & \(4.295\pm0.120\) & \(3.854\pm0.122\) & \(20.617\pm1.204\) & \(15.489\pm1.506\)\\
\bottomrule
\end{tabular*}
\end{table}

\begin{figure}[H]
\centering
\includegraphics[width=1\linewidth]{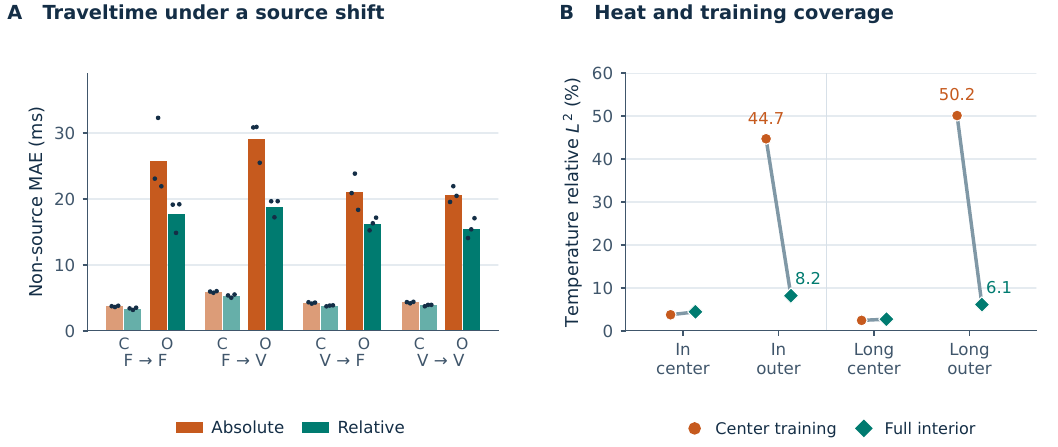}
\caption{\textbf{Two distinct comparisons of source regions.} (A) T1 holds central training fixed. For each train--evaluation pair, the bars show seed means for central (C) and outer (O) sources, with dots for individual seeds. (B) H2 holds the relative architecture fixed. Each line connects two training designs evaluated on the same source stratum. The vertical scales represent different errors.}
\label{fig:coverage}
\end{figure}

In a post hoc paired check, the outer gain exceeds the central gain for all 12 combinations of training family, evaluation family and seed. Their mean differences range from 0.78 to 16.98~ms (\appref{app:budget}). Outer errors still reach 15--19~ms. Paths, offsets and boundary distances change together, and each outer group includes a surface source. We cannot isolate an effect of surface proximity.

\para{Changing the training region for heat conduction}
For H2, enlarging coverage from the center to the full interior reduces outer error from 44.74\% to 8.19\% in the In group and from 50.16\% to 6.10\% in the Long group. The same change increases central errors from 3.73\% to 4.41\% and from 2.42\% to 2.69\%, respectively. With four training sources per medium, covering more locations reduces the density of examples in the center. 

Weighting central and outer errors by their fractions of the interior lattice (one quarter and three quarters) gives 34.49\% versus 7.24\% for In and 38.22\% versus 5.25\% for Long. These stratified estimates describe H2. H1 draws locations directly from the full interior and uses different fitted models.
\pg
\subsection{Temperature accuracy and heat balance}
\label{sec:balance}

A Dirichlet condition fixes temperature at the boundary, whereas power loss depends on its normal derivative. We test whether the early gates improve both quantities. In H1 we compare \ms{} with \rel{}, which receives the same relative geometry at the terminal array only. We use the same finite-volume faces as in the reference calculation. Denote the set of interior-to-boundary faces by \(\mathcal F_\partial\), their harmonic conductivities by \(k_{ij}\) and the supplied power by \(Q_h=h^2\sum_{i\in I} q_i=1\). Define
\begin{equation}
  \Phi_h(\widehat u)=\sum_{(i,j)\in\mathcal F_\partial}
  k_{ij}\,\frac{\widehat u_i-\widehat u_j}{h}\,h,\qquad
  \imb(\widehat u)=\frac{|\Phi_h(\widehat u)-Q_h|}{Q_h}.
  \label{eq:balance}
\end{equation}
We take the absolute value separately for each source before averaging. Opposite errors on different faces of a given prediction can still cancel.

\begin{figure}[H]
\centering
\includegraphics[width=1\linewidth]{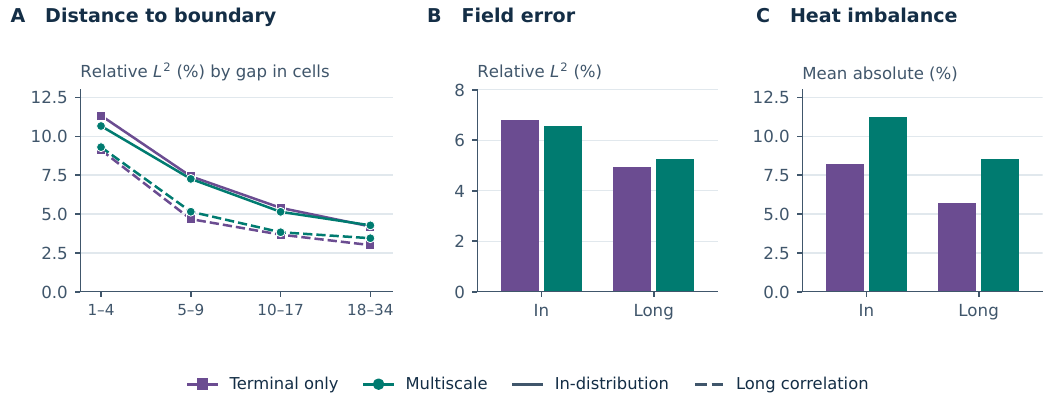}
\caption{\textbf{Adding early relative products in H1.} (A) Sources are grouped by distance to the nearest boundary in grid cells. Solid curves represent In media and dashed curves Long media. (B,C) The same two trained models are assessed by temperature error and global heat imbalance. All panels report means.}
\label{fig:balance}
\end{figure}

\begin{table}[H]
\caption{\textbf{Temperature and flux diagnostics.} Each row covers 800 fields. Interior MAE is multiplied by \(10^3\). The last three columns give the mean, 95th percentile and maximum of \(100\imb\).}
\label{tab:flux}
\centering\tabfont
\begin{tabular*}{\linewidth}{@{\extracolsep{\fill}}llrrrrr@{}}
\toprule
 & & Relative \(L^2\) & Interior & \multicolumn{3}{c}{Heat imbalance (\%)}\\
\cmidrule(l){5-7}
Medium & Model & (\%) & MAE & Mean & P95 & Maximum\\
\midrule
In   & \rel & 6.795 & 2.005 & 8.22  & 20.93 & 71.47\\
     & \ms  & 6.560 & 2.007 & 11.23 & 29.48 & 77.92\\
Long & \rel & 4.952 & 1.379 & 5.71  & 16.16 & 77.22\\
     & \ms  & 5.258 & 1.474 & 8.55  & 21.29 & 67.87\\
\bottomrule
\end{tabular*}
\end{table}

On familiar materials, adding the early products decreases mean relative \(L^2\) error by 0.235 percentage points (paired interval \([-0.447,-0.036]\) for \ms{} minus \rel{}). Only 57 of 100 media improve. Interior MAE changes little, while mean absolute heat imbalance increases by 3.01 percentage points. On Long media the terminal model has both the lower mean field error and the lower mean imbalance. The field difference is \(+0.306\) percentage points with interval \([0.117,0.498]\), and 32 of 100 media favor \ms{}.

\para{Interpreting the edge effect}
For \ms{} on In media, moving from the central group to within four cells of a wall raises mean relative error from 4.27\% to 10.67\%. At the same time, interior MAE falls from \(2.695\times10^{-3}\) to \(1.179\times10^{-3}\). Absolute and relative errors weight small temperature fields differently. The ranking of the edge and central groups thus depends on the error metric.
\pg

\subsection{Structural checks}
\label{sec:struct}

\para{Constant input and padding}
We fit a broadcast FC-DeepONet (FC) and \ms{} on FlatVel-A with interior sources and direct traveltime supervision (\appref{app:diagnostic}). We then predict at speeds of 2, 3 and 4~\(\mathrm{km\,s^{-1}}\) for sources in \(\{5,20,35,50,65\}^2\). We compare with exact point-source traveltimes and count a prediction as nearly constant if its range is below \(10^{-3}\)~ms.

\begin{figure}[H]
\centering
\includegraphics[width=.96\linewidth]{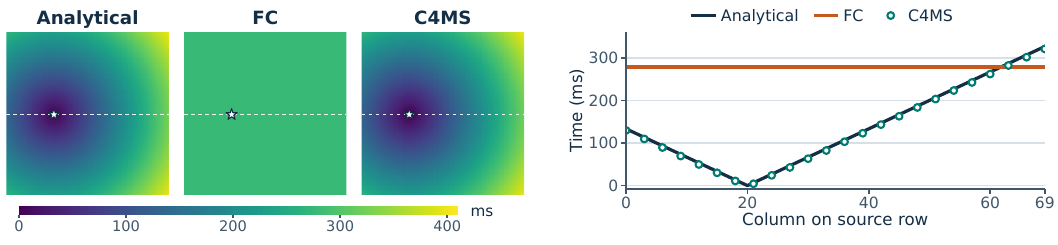}
\caption{\textbf{Homogeneous medium at 3~km/s.} Both models use replicate padding throughout training and inference. The star marks row 35, column 20. Along the dashed line FC predicts 278.52~ms everywhere. The \ms{} markers show every third column.}
\label{fig:constant}
\end{figure}

\begin{table}[H]
\caption{\textbf{Direct traveltime with replicate padding.} The left pair gives validation MAE on heterogeneous media. The right pair concerns the 75 homogeneous fields for models trained with replicate padding. All MAEs omit the source node and are in ms.}
\label{tab:constant}
\centering\tabfont
\begin{tabular*}{\linewidth}{@{\extracolsep{\fill}}lrrrr@{}}
\toprule
&\multicolumn{2}{c}{FlatVel-A validation} & \multicolumn{2}{c}{Constant speed}\\
\cmidrule(lr){2-3}\cmidrule(l){4-5}
Model & Zero & Replicate & Nearly constant & MAE\\
\midrule
FC & 2.020 & 68.292 & 75 / 75 & 115.050\\
\ms & 2.027 & 2.056 & 0 / 75 & 2.501\\
\bottomrule
\end{tabular*}
\end{table}

Even the best constant per field (the median over non-source nodes) incurs 99.503~ms on average. FC exceeds this bound and \ms{} falls well below it. The two networks also differ in other respects, so this diagnostic cannot isolate the contribution of a single layer.

\para{Quarter-turn consistency}
For 16 fixed H1 cases we rotate conductivity and source together by \(90^\circ\). The mean relative \(L^2\) discrepancies against the rotated predictions are \(3.95\times10^{-7}\) for \absfive{}, \(3.61\times10^{-7}\) for \ms{} and \(3.32\times10^{-7}\) for \rel{}. These ratios check Proposition~\ref{prop:rot} numerically on sampled inputs.

\subsection{Computational cost}

\begin{table}[H]
\caption{\textbf{Measured cost of the H1 models.} The timing columns refer to one NVIDIA GeForce RTX 5080. The last column divides the batch time by eight. It measures throughput at that batch size.}
\label{tab:time}
\centering\tabfont
\begin{tabular*}{\linewidth}{@{\extracolsep{\fill}}lrrrr@{}}
\toprule
Model & Parameters & Training (s/epoch) & Inference (ms/batch) & ms/field\\
\midrule
\absfive & 1,584,745 & 11.239 & 19.270 & 2.409\\
\ms      & 1,584,745 & 11.432 & 19.158 & 2.395\\
\rel     & 1,538,489 &  9.520 & 15.892 & 1.987\\
\bottomrule
\end{tabular*}
\end{table}

Epoch times include validation and periodic prediction snapshots. Inference times are medians of seven synchronized forward passes on a resident batch after three warm-up passes. The two five-site variants have comparable recorded costs. The terminal model uses 46,256 fewer parameters and about 17\% less time per field than \ms{}. Timings exclude transfers and numerical solves.
\pg
\section{Discussion and conclusions}
\label{sec:discuss}

\subsection{What carries across equations?}

The eikonal and heat equations place the source in different parts of the mathematical problem. A point condition selects the origin of a first arrival. A distributed right-hand side supplies power to an elliptic system. In both cases, each output location has a meaningful displacement from the source before any information about the material is available. Encoding this displacement at the feature locations reduces the need for the network to reconstruct position from other cues. The constant-speed example makes this distinction exact under a restricted class of layers.

The matched comparisons support this explanation within the tested architecture. With a fixed number of products, changing from a broadcast source embedding to local relative inputs lowers field error in both equations. Each task has its own supervised fit, coefficient statistics and coordinate units. What carries between the tasks is the design of the conditioning map. No trained parameters pass from one equation to the other.

Two distinctions limit the interpretation. First, a network could instead receive explicit absolute receiver coordinates along with a broadcast source. Our comparison leaves open how well such a model could learn the subtraction. Second, both five-site models respect the same discrete rotations. Their errors differ even when their rotation discrepancies are close to floating-point precision. Estimating the independent contribution of rotation symmetry would require a separate controlled comparison.

\subsection{Geometry, coverage and physical error}

The strongest traveltime gains occur outside the central training region. Yet the remaining errors there are several times their central values. Local geometry tells the network where the source is, but it does not determine the sequence of material interfaces along a fastest path. Likewise, the offset between a heater and a receiver contains no explicit information about the thermal resistance between that receiver and each wall. The change in H2 shows how much training support can matter even when every layer already receives the intended geometry.

The heat result also distinguishes two objectives that often accompany field prediction. The squared error in \eqn{eq:loss} averages over the whole grid. The flux in \eqn{eq:balance} depends on a narrow band of values next to the boundary, weighted by local conductivity. A small systematic bias in that band can change total power appreciably. A field predictor intended for power accounting should therefore be evaluated on flux directly. In these experiments terminal conditioning has the smaller mean imbalance on both material groups. It also has lower field error on the longer correlation lengths. A wider sweep of material length scales and independent fits would be needed to infer a rule for choosing the number of conditioned levels.

\subsection{Limits of the evidence}

All experiments use synthetic, isotropic, two-dimensional media on a fixed square grid with a single source. The heat comparison has one training seed, and its two sampling protocols reuse media. Our results do not address resolution transfer, three-dimensional propagation, anisotropy, measurement noise or interacting sources. Numerical reference errors also enter the training labels. The checks in \appref{app:data} assess the label generation procedure separately from network prediction.

For the two supervised problems considered here, a signed source displacement at each feature location improves on broadcasting the source at the same locations. The appropriate conditioning depth depends on the requested observable. Broad source coverage remains important, and a temperature surrogate intended to predict energy flow needs a separate balance check.

\begingroup\small
\para{Data and code availability}
The velocity families are available through OpenFWI \citep{openfwi}. Traveltime labels and heat fields were generated numerically as described in \appref{app:data}. The project-specific training code, model weights and generated datasets are not distributed with this manuscript.

\para{Use of generative AI}
OpenAI Codex assisted with writing code, running experiments, analyzing results, preparing figures and drafting the manuscript. The authors take responsibility for the content.\par
\endgroup
\pg
\appendix
\section{Implementation of the conditioning operator}
\label{app:net}

\subsection{Sampling geometry}
In one dimension let \(b,j,r\) denote the first nominal center, the spacing of successive centers and the nominal receptive-field width in input grid units. Starting from \((0,1,1)\), a layer with kernel width \(K\), stride \(S\), symmetric padding \(P\) and unit dilation gives
\begin{equation}
  b'=b+\left(\frac{K-1}{2}-P\right)j,\qquad
  j'=Sj,\qquad r'=r+(K-1)j.
  \label{eq:rf}
\end{equation}
The two axes follow the same recursion. At every site in \tabref{tab:anchors}, \(b+(n-1)j/2=34.5\). The physical center at input index \(b+jp\) therefore agrees with \eqn{eq:anchor}. Receptive-field widths in this calculation include padded positions. They do not estimate the learned influence of a given input node.

\begin{table}[H]
\caption{\textbf{Geometry immediately before each product.} The last column counts scalar entries per location, including the four orientations in each regular feature group.}
\label{tab:anchors}
\centering\tabfont
\begin{tabular*}{\linewidth}{@{\extracolsep{\fill}}lrrrrr@{}}
\toprule
Site & Width \(n\)& First center \(b\)& Spacing \(j\)& Field width \(r\)& Channels \(c\)\\
\midrule
1 & 70 & 0   & 1  & 3  & 32\\
2 & 35 & 0.5 & 2  & 8  & 32\\
3 & 18 & 0.5 & 4  & 28 & 128\\
4 &  9 & 2.5 & 8  & 48 & 128\\
5 &  5 & 2.5 & 16 & 96 & 256\\
\bottomrule
\end{tabular*}
\end{table}

\subsection{Orientation channels and multipliers}
For a two-vector \(q\) we stack \(R^{-g}q\), \(g=0,1,2,3\), to form two groups of four orientation channels. A regular affine layer with group indices \(a,b\) and orientation indices \(g,t\) has the form
\begin{equation}
    [Lz]_{a,g}=\beta_a+\sum_{b}\sum_{t=0}^3 W_{a,b,(t-g)\bmod 4}\,z_{b,t}.
\end{equation}
A quarter-turn of the coordinates shifts the orientation index by one. The tied weights and pointwise activations preserve this action. We use hidden widths of 24 and 64 groups, each with a SiLU activation, then map to \(c/4\) groups. The first four multipliers have an affine output initialized with zero weights and unit bias, so each early product initially preserves its input. Their learned values can have either sign. The terminal multiplier uses an output ReLU. Spatial convolutions tie their weights by rotating kernels through multiples of \(90^\circ\) and shifting the input orientation index.

\subsection{Forward evaluation}
\begin{enumerate}[label=\arabic*.,leftmargin=1.65em,itemsep=2pt]
\item Lift the scalar medium to 32 channels by a \(3\times3\) convolution. Apply the first product and \(2\times2\) average pooling. A 32-channel convolution leads to the second product.
\item Use a stride-two convolution followed by two stride-one convolutions with successive widths \(64,64,128\). Apply the third product and average pooling. A 128-channel convolution leads to the fourth product.
\item Apply a stride-two and then a stride-one 256-channel convolution. Multiply the result by the terminal source embedding. All encoder kernels are \(3\times3\) with padding one. Use SiLU after the first six convolutions, ReLU after the seventh and a linear eighth output.
\item Upsample by nearest neighbors with successive factors \(5,2,2,2\). Follow each increase by two \(5\times5\) convolutions with padding two, using widths \(256,128,64,32\) for the four stages. Use ReLU after each except the last, which projects to 32 scalar channels.
\item Crop the central \(70\times70\) nodes of the \(200\times200\) array and apply a scalar \(1\times1\) readout. For heat, set boundary values to zero. 
\end{enumerate}
\pg
\section{Reference solvers and sampling details}
\label{app:data}

\subsection{Velocity models and traveltime labels}
The two OpenFWI families provide velocity arrays only. We retain their native \(70\times70\) resolution and express speeds in \(\mathrm{km\,s^{-1}}\). The arrays are grouped by their original velocity identifiers and checked for duplicate fields across splits. The centered source given to the network is \(s=0.02\,i_s-0.69\,\mathbf1\) in km. Sources are redrawn for each medium and then fixed for all models and seeds. Within the central region we draw one point in each \(17\times17\) quadrant. An outer draw uses the part of each quadrant outside the central square, subject to the top-row rule in \secref{sec:design}.

The level-set array supplied to the fast marching solver equals \(+1\) at \(i_s\) and \(-1\) elsewhere. We use \texttt{scikit-fmm} 2023.04.02 with \texttt{travel\_time}, \texttt{dx=0.02} and \texttt{order=2}. This choice places a sign change between the source and each immediate neighbor. Replacing the source label by zero after solving would change the regression problem. The analytical constant-speed check in \secref{sec:struct} instead uses exact point-source distances at all receivers.

\subsection{Random conductivities and source sampling}
For each material, generate independent standard normal entries on a padded grid. Smooth with a Gaussian of standard deviation \(w=69\ell/\sqrt{2}\) grid cells using a reflected boundary and discard \(\lceil4w\rceil\) cells on each side. For the resulting \(70\times70\) field \(z\), form
\begin{equation}
     k_i=\operatorname{clip}_{[0.25,4]}
       \left[\exp\!\left(\frac{z_i-\overline z}{2\,\operatorname{sd}(z)}\right)\right].
     \label{eq:k}
\end{equation}
We compute the mean and population standard deviation separately for each medium. The stated length \(\ell\) parameterizes the Gaussian construction before standardization, exponentiation and clipping.

H1 draws random indices from a row-major list of interior sites using NumPy's PCG64 generator, with seeds \(202612061\), \(202612062\) and \(202612063\) for training, validation and evaluation, respectively. Each index pair \(i_s\) maps to \(s=i_s/69-\mathbf1/2\). H2 uses quadrant-stratified sampling with a common initialization for the two training regions. In both protocols we use the same material identifiers and correlation lengths across models.

\subsection{Discrete diffusion operator and checks}
For neighbors \(i\) and \(j\) let \(k_{ij}=2k_i k_j/(k_i+k_j)\). With \(N(i)\) the four axial neighbors, the interior equations are
\begin{equation}
  \sum_{j\in N(i)}k_{ij}(u_i-u_j)=h^2 q_i(s), \quad i\in I,
  \qquad u_j=0 \quad\text{on boundary nodes}.
  \label{eq:fv}
\end{equation}
One sparse LU factorization per medium serves all right-hand sides. Interior faces occur twice with opposite signs when \eqn{eq:fv} is summed over \(I\). This leaves exactly the \(4\times68\) boundary faces in \eqn{eq:balance}. For H1 the largest reference imbalance after storage is below \(1.6\times10^{-8}\) as a ratio. Even exact global balance would leave local residuals undetermined.

The H1 reference calculation used SciPy 1.13.1 in double precision, with the largest relative linear-system residual below \(7.6\times10^{-14}\). For \(k=1\) on the unit square in coordinates \(X,Y\in[0,1]\), a manufactured solution \(\sin(\pi X)\sin(\pi Y)\) with its analytical forcing gives relative error \(1.73\times10^{-4}\). On one heterogeneous instance, the solution on the 70-node grid differs from a restricted 139-node solution by \(5.98\times10^{-4}\) in relative \(L^2\). This is a solver check on a single instance. We train and evaluate the networks only at 70 nodes per side.

\para{Implementation and examples}
Training used PyTorch 2.7.1 and CUDA 12.8. T1 held-out scoring used single precision on the CPU. The selected H1 epochs are 98, 95 and 94 for \absfive{}, \ms{} and \rel{}, respectively. \figref{fig:fields} uses seed 19 snapshots of \ms{} at epochs 300 and 100. The source indices (row, column) are \((50,49)\) for CurveFault-B and \((35,27)\) for H1.
\pg

\section{Checkpoint budgets and paired uncertainty}
\label{app:budget}
We train the T1 models for 300 epochs and record the best validation checkpoint up to each of three budgets. The 100- and 200-epoch entries are prefixes of the same training trajectories as the 300-epoch entries. Each comparison uses the same evaluation media and sources for the two models. A grid point, a different source in the same medium, and a later checkpoint are all dependent observations.

\begin{table}[H]
\caption{\textbf{Cross-family outer-source MAE for individual runs.} Epochs are the selected checkpoints for \absfive{} / \ms{}. The difference \(\Delta\) is \ms{} minus \absfive{} in ms. The paired 95\% intervals condition on the seed and the two selected models.}
\label{tab:budgets}
\centering
\small\renewcommand{\arraystretch}{1.18}\setlength{\tabcolsep}{3pt}
\begin{tabular*}{\linewidth}{@{\extracolsep{\fill}}lrrrrrrr@{}}
\toprule
Direction & Budget & Seed & Epochs & \absfive & \ms & \(\Delta\) & 95\% interval\\
\midrule
\FV & 100 & 7 & 99 / 98 & 38.884 & 18.119 & \(-20.765\) & \([-21.469,-20.061]\) \\
 &  & 19 & 98 / 97 & 25.626 & 20.380 & \(-5.246\) & \([-5.761,-4.743]\) \\
 &  & 23 & 97 / 97 & 23.720 & 23.543 & \(-0.177\) & \([-0.620,0.256]\) \\
\addlinespace[4pt]
\FV & 200 & 7 & 191 / 191 & 32.301 & 17.615 & \(-14.686\) & \([-15.307,-14.066]\) \\
 &  & 19 & 197 / 197 & 27.398 & 19.777 & \(-7.620\) & \([-8.292,-6.977]\) \\
 &  & 23 & 193 / 200 & 26.237 & 20.404 & \(-5.833\) & \([-6.473,-5.216]\) \\
\addlinespace[4pt]
\FV & 300 & 7 & 293 / 290 & 30.877 & 17.193 & \(-13.684\) & \([-14.239,-13.126]\) \\
 &  & 19 & 298 / 293 & 30.796 & 19.621 & \(-11.174\) & \([-12.052,-10.331]\) \\
 &  & 23 & 279 / 291 & 25.447 & 19.632 & \(-5.815\) & \([-6.341,-5.287]\) \\
\midrule
\VF & 100 & 7 & 99 / 97 & 22.131 & 15.338 & \(-6.794\) & \([-7.029,-6.559]\) \\
 &  & 19 & 99 / 100 & 22.765 & 16.797 & \(-5.968\) & \([-6.223,-5.722]\) \\
 &  & 23 & 94 / 100 & 20.769 & 18.675 & \(-2.095\) & \([-2.362,-1.823]\) \\
\addlinespace[4pt]
\VF & 200 & 7 & 199 / 181 & 24.315 & 15.356 & \(-8.959\) & \([-9.192,-8.728]\) \\
 &  & 19 & 189 / 198 & 21.386 & 14.224 & \(-7.162\) & \([-7.439,-6.887]\) \\
 &  & 23 & 191 / 200 & 18.307 & 17.191 & \(-1.116\) & \([-1.334,-0.897]\) \\
\addlinespace[4pt]
\VF & 300 & 7 & 285 / 291 & 23.808 & 16.286 & \(-7.522\) & \([-7.725,-7.323]\) \\
 &  & 19 & 296 / 294 & 20.856 & 15.207 & \(-5.648\) & \([-5.887,-5.408]\) \\
 &  & 23 & 299 / 299 & 18.319 & 17.134 & \(-1.184\) & \([-1.385,-0.983]\) \\
\bottomrule
\end{tabular*}
\end{table}

\para{Effect of the selection budget}
For \FV{} and seed 23, the 100-epoch interval includes zero. In the same run, the within-family outer error is 24.131~ms for \ms{} and 19.492~ms for \absfive{}, giving a difference of \(+4.639\)~ms with interval \([4.351,4.935]\). For \VF{}, the three-seed mean for \ms{} is 15.590~ms at 200 epochs and 16.209~ms at 300. Improving validation error in the training family and central region does not ensure a monotone decrease in the error elsewhere. We keep the full-budget result as the primary comparison.

\para{Resampling}
For each T1 comparison, let \(d_m\) be the difference of the two four-source means in medium \(m\). We sample \(1{,}000\) medium indices with replacement and take the mean of the corresponding \(d_m\). The random generator seed is \(20261203+t+B\), where \(t\) is the training seed and \(B\) the epoch budget. For H1 we use the eight-source means of 100 media per material group and a generator seed of 123. These descriptive intervals are marginal for each comparison, with no correction for multiple comparisons. The same trained model contributes to different evaluation groups.

\para{Paired source regions}
For each medium we subtract the central gain from the outer gain, defining gain as \absfive{} error minus \ms{} error. At 300 epochs this difference is positive for 61.0--99.7\% of media across the 12 comparisons in \secref{sec:coverage}. These are descriptive checks on shared models and media. Each fit is evaluated on two velocity families.

\pg
\section{Supplementary traveltime diagnostics}
\label{app:diagnostic}

\subsection{Direct and factorized targets}
The factorization used in FC-DeepONet \citep{mei} supplies a known distance dependence. For a source at \(s\) it writes
\begin{equation}
      T_0(x,s)=\frac{\|x-s\|_2}{v(s)},\qquad
      T(x,s)=T_0(x,s)\,\tau(x,s).
\end{equation}
The factorized fit learns \(\tau\), with a unit target at the source. Its prediction is multiplied by \(T_0\) before evaluating traveltime. Away from the source, an error in \(\tau\) thus contributes to absolute time error in proportion to \(T_0\). Fitting \(T\) directly avoids this reweighting and omits the prescribed distance field from the output.

We compare separate fits using 500 training and 100 validation media with four sources each, training seed 123, Adam at an initial rate of \(10^{-4}\), one medium per batch and 501 epochs. We select by validation MSE in the trained quantity and report non-source validation MAE after conversion to milliseconds. The 501-epoch series uses \(T_h(s)=0\) and \(\tau_h(s)=1\) at the source node, including in the padding experiment. T1 keeps the raw FMM value. The two protocols also differ in training set size and model selection, so we report their scores separately. Surface and interior sources define separate fits.

\begin{table}[H]
\caption{\textbf{Validation MAE (ms) for the two targets.} Each column pair belongs to one architecture. Daggers mark the five results reused from earlier fits. Nine of the twelve pairs were trained entirely within the same series.}
\label{tab:tau}
\centering\tabfont
\begin{tabular*}{\linewidth}{@{\extracolsep{\fill}}llrrrr@{}}
\toprule
& & \multicolumn{2}{c}{FC} & \multicolumn{2}{c}{\ms}\\
\cmidrule(lr){3-4}\cmidrule(l){5-6}
Family & Source & \(T_0\widehat\tau\) & Direct \(T\) & \(T_0\widehat\tau\) & Direct \(T\)\\
\midrule
FlatVel-A & Surface & 0.946 & 1.096 & 0.536 & \(1.161^\dagger\)\\
 & Interior & 9.972 & 2.020 & 8.307 & 2.027\\
CurveVel-B & Surface & \(9.867^\dagger\) & \(8.013^\dagger\) & 10.761 & 6.908\\
 & Interior & 40.464 & 11.563 & 23.456 & 8.014\\
CurveFault-B & Surface & 26.495 & 11.104 & \(24.116^\dagger\) & \(10.146^\dagger\)\\
 & Interior & 29.863 & 9.947 & 21.958 & 6.517\\
\bottomrule
\end{tabular*}
\end{table}

Direct supervision has lower error in all six interior pairs. Both FlatVel-A surface pairs favor factorization. The source condition built into \(T_0\) can be useful, and the observed preference for direct \(T\) is specific to these experiments.

\subsection{A padding change after training}
For speeds of 2, 3 and 4~\(\mathrm{km\,s^{-1}}\), respectively, zero-trained FC gives homogeneous MAEs of 4.137, 3.426 and 4.434~ms with zero padding. With its weights fixed and replicate padding substituted at inference, the errors rise to 156.385, 99.779 and 73.739~ms. For \ms{} the corresponding change is from 3.064, 2.216 and 1.286~ms to 138.782, 95.504 and 53.399~ms. Training \ms{} with replicate padding from initialization gives 3.778, 2.165 and 1.560~ms. The homogeneous cases never enter model selection.

\subsection{Intervening on the terminal gate}
For a direct-\(T\) \ms{} model trained on FlatFault-A surface sources with seed 123, we take ten validation media and pair each of four sources A with the next source B cyclically. Write each terminal gate vector as \(a e\), where \(a\) is its norm and \(e\) its unit vector across 256 channels. Holding A's encoded features fixed, we replace its gate by \(a_{\mathrm A}e_{\mathrm B}\) at all 25 sites. In all 40 cases the predicted minimum lies closer to B and the MAE over all 4,900 nodes is lower against B's reference. Replacing only the norm, \(a_{\mathrm B}e_{\mathrm A}\), gives zero such cases. The mean relative gate changes are 46.2\% and 18.7\%, respectively. Unequal perturbation sizes preclude a quantitative ranking of the two components. The 40 interventions share ten media.
\pg


\begin{thebibliography}{16}
\providecommand{\natexlab}[1]{#1}
\providecommand{\url}[1]{\texttt{#1}}
\expandafter\ifx\csname urlstyle\endcsname\relax
  \providecommand{\doi}[1]{doi: #1}\else
  \providecommand{\doi}{doi: \begingroup \urlstyle{rm}\Url}\fi

\bibitem[Chen et~al.(2021)Chen, Zhao, Gong, Zhang, Zhou, Chen, and Yao]{chen}
X.~Chen, X.~Zhao, Z.~Gong, J.~Zhang, W.~Zhou, X.~Chen, and W.~Yao.
\newblock A deep neural network surrogate modeling benchmark for temperature
  field prediction of heat source layout.
\newblock \emph{Science China Physics, Mechanics \& Astronomy}, 64\penalty0
  (11), 2021.
\newblock \doi{10.1007/s11433-021-1755-6}.

\bibitem[Cohen and Welling(2016)]{cohen}
T.~Cohen and M.~Welling.
\newblock Group equivariant convolutional networks.
\newblock In \emph{Proceedings of the 33rd International Conference on Machine
  Learning}, volume~48, pages 2990--2999, 2016.
\newblock \href{https://proceedings.mlr.press/v48/cohenc16.html}{PMLR}.

\bibitem[Deng et~al.(2022)Deng, Feng, Wang, Zhang, Jin, Feng, Zeng, Chen, and
  Lin]{openfwi}
C.~Deng, S.~Feng, H.~Wang, X.~Zhang, P.~Jin, Y.~Feng, Q.~Zeng, Y.~Chen, and
  Y.~Lin.
\newblock {OpenFWI}: Large-scale multi-structural benchmark datasets for full
  waveform inversion.
\newblock In \emph{Advances in Neural Information Processing Systems},
  volume~35, 2022.
\newblock \doi{10.52202/068431-0435}.

\bibitem[Garc{\'i}a-Castellanos et~al.(2025)Garc{\'i}a-Castellanos, Wessels,
  van~den Berg, Duits, Pelt, and Bekkers]{enes}
A.~Garc{\'i}a-Castellanos, D.~R. Wessels, N.~J. van~den Berg, R.~Duits, D.~M.
  Pelt, and E.~J. Bekkers.
\newblock Equivariant eikonal neural networks: Grid-free, scalable travel-time
  prediction on homogeneous spaces.
\newblock In \emph{Advances in Neural Information Processing Systems},
  volume~38, pages 168503--168543, 2025.
\newblock \doi{10.52202/085713-5076}.

\bibitem[Helwig et~al.(2023)Helwig, Zhang, Fu, Kurtin, Wojtowytsch, and
  Ji]{gfno}
J.~Helwig, X.~Zhang, C.~Fu, J.~Kurtin, S.~Wojtowytsch, and S.~Ji.
\newblock Group equivariant {Fourier} neural operators for partial differential
  equations.
\newblock In \emph{Proceedings of the 40th International Conference on Machine
  Learning}, volume 202, pages 12907--12930, 2023.
\newblock \href{https://proceedings.mlr.press/v202/helwig23a.html}{PMLR}.

\bibitem[Kayhan and van Gemert(2020)]{kayhan}
O.~S. Kayhan and J.~C. van Gemert.
\newblock On translation invariance in {CNNs}: Convolutional layers can exploit
  absolute spatial location.
\newblock In \emph{Proceedings of the IEEE/CVF Conference on Computer Vision
  and Pattern Recognition}, 2020.
\newblock
  \href{https://openaccess.thecvf.com/content_CVPR_2020/papers/Kayhan_On_Translation_Invariance_in_CNNs_Convolutional_Layers_Can_Exploit_Absolute_CVPR_2020_paper.pdf}{CVF
  Open Access}.

\bibitem[Kovachki et~al.(2023)Kovachki, Li, Liu, Azizzadenesheli, Bhattacharya,
  Stuart, and Anandkumar]{kovachki}
N.~Kovachki, Z.~Li, B.~Liu, K.~Azizzadenesheli, K.~Bhattacharya, A.~Stuart, and
  A.~Anandkumar.
\newblock Neural operator: Learning maps between function spaces with
  applications to {PDEs}.
\newblock \emph{Journal of Machine Learning Research}, 24\penalty0
  (89):\penalty0 1--97, 2023.
\newblock \href{https://jmlr.org/papers/v24/21-1524.html}{Publisher version}.

\bibitem[Liu et~al.(2018)Liu, Lehman, Molino, Such, Frank, Sergeev, and
  Yosinski]{coordconv}
R.~Liu, J.~Lehman, P.~Molino, F.~P. Such, E.~Frank, A.~Sergeev, and
  J.~Yosinski.
\newblock An intriguing failing of convolutional neural networks and the
  {CoordConv} solution.
\newblock In \emph{Advances in Neural Information Processing Systems},
  volume~31, 2018.
\newblock
  \href{https://proceedings.neurips.cc/paper/2018/hash/60106888f8977b71e1f15db7bc9a88d1-Abstract.html}{Proceedings}.

\bibitem[Liu et~al.(2026)Liu, Archibong, Waheed, Wang, and Song]{liu}
Z.~Liu, G.~Archibong, U.~B. Waheed, S.~Wang, and C.~Song.
\newblock Physics-informed {Fourier-DeepONet} for a generalized eikonal
  solution.
\newblock \emph{Computers \& Geosciences}, 206:\penalty0 106026, 2026.
\newblock \doi{10.1016/j.cageo.2025.106026}.

\bibitem[Lu et~al.(2021)Lu, Jin, Pang, Zhang, and Karniadakis]{deeponet}
L.~Lu, P.~Jin, G.~Pang, Z.~Zhang, and G.~E. Karniadakis.
\newblock Learning nonlinear operators via {DeepONet} based on the universal
  approximation theorem of operators.
\newblock \emph{Nature Machine Intelligence}, 3:\penalty0 218--229, 2021.
\newblock \doi{10.1038/s42256-021-00302-5}.

\bibitem[Mei et~al.(2024)Mei, Zhang, Zhu, Gou, and Gao]{mei}
Y.~Mei, Y.~Zhang, X.~Zhu, R.~Gou, and J.~Gao.
\newblock Fully convolutional network-enhanced {DeepONet}-based surrogate of
  predicting the travel-time fields.
\newblock \emph{IEEE Transactions on Geoscience and Remote Sensing},
  62:\penalty0 1--12, 2024.
\newblock \doi{10.1109/TGRS.2024.3401196}.

\bibitem[Perez et~al.(2018)Perez, Strub, de~Vries, Dumoulin, and
  Courville]{film}
E.~Perez, F.~Strub, H.~de~Vries, V.~Dumoulin, and A.~Courville.
\newblock {FiLM}: Visual reasoning with a general conditioning layer.
\newblock In \emph{Proceedings of the AAAI Conference on Artificial
  Intelligence}, volume~32, 2018.
\newblock \doi{10.1609/aaai.v32i1.11671}.

\bibitem[Sethian(1996)]{sethian}
J.~A. Sethian.
\newblock A fast marching level set method for monotonically advancing fronts.
\newblock \emph{Proceedings of the National Academy of Sciences}, 93\penalty0
  (4):\penalty0 1591--1595, 1996.
\newblock \doi{10.1073/pnas.93.4.1591}.

\bibitem[Son et~al.(2026)Son, Cho, and Hahn]{leno}
H.~Son, S.~W. Cho, and J.~Hahn.
\newblock A lower-envelope eikonal neural operator, 2026.
\newblock \href{https://arxiv.org/abs/2611.16240}{arXiv:2611.16240}.

\bibitem[Tian et~al.(2020)Tian, Shen, and Chen]{condinst}
Z.~Tian, C.~Shen, and H.~Chen.
\newblock Conditional convolutions for instance segmentation.
\newblock In \emph{Computer Vision -- ECCV 2020}, pages 282--298, 2020.
\newblock \href{https://arxiv.org/abs/2003.05664}{arXiv:2003.05664}.

\bibitem[Zhao et~al.(2023)Zhao, Gong, Zhang, Yao, and Chen]{zhao}
X.~Zhao, Z.~Gong, Y.~Zhang, W.~Yao, and X.~Chen.
\newblock Physics-informed convolutional neural networks for temperature field
  prediction of heat source layout without labeled data.
\newblock \emph{Engineering Applications of Artificial Intelligence},
  117:\penalty0 105516, 2023.
\newblock \doi{10.1016/j.engappai.2022.105516}.

\end{thebibliography}
\end{document}